\documentclass[letterpaper]{article}
\usepackage[preprint]{a3rp-arxiv}
\usepackage[hyphens]{url} % DO NOT CHANGE THIS
\usepackage{graphicx} % DO NOT CHANGE THIS
\usepackage{natbib} % DO NOT CHANGE THIS AND DO NOT ADD OPTIONS
\usepackage{caption} % DO NOT CHANGE THIS AND DO NOT ADD OPTIONS
\usepackage{amsmath,amssymb}
\usepackage{mathtools}
\usepackage{booktabs}
\usepackage{multirow}
\usepackage{array}
\usepackage{tabularx}
\usepackage[hidelinks]{hyperref}
\usepackage{cleveref}
\usepackage{listings}

\newcommand{\prompttask}[1]{\underline{\strut\ttfamily\scriptsize #1}}

\lstdefinestyle{prompt}{
  basicstyle=\ttfamily\scriptsize,
  breaklines=true,
  breakatwhitespace=true,
  columns=fullflexible,
  keepspaces=true,
  showstringspaces=false,
  escapeinside={(*@}{@*)},
  aboveskip=0.25\baselineskip,
  belowskip=0.25\baselineskip
}

\usepackage{color}

\newcommand{\method}{A$^3$RP}
\newcommand{\ar}{AR}
\newcommand{\irp}{APP}
\newcommand{\rp}{RP}
\newcommand{\arrp}{ASP}
\newcommand{\rxnscribe}{RxnScribe}
\newcommand{\rxnim}{RxnIM}
\newcommand{\rxncaption}{RxnCaption}
\newcommand{\mainpaperref}[2]{\ref{#1}}

\title{Arrow as Anchor: Inductive-Bias Guided Reaction Parsing for Chemical Diagrams}
\author{%
  Zezhong Wu\textsuperscript{1,2},
  Ruochen Deng\textsuperscript{1,2},
  Jianting Tang\textsuperscript{1,2},
  Zewen Ding\textsuperscript{1,2},\\
  Shizhuo Hou\textsuperscript{1,2},
  Shida Wang\textsuperscript{1,2},
  Haoyu Cao\textsuperscript{1,2},
  Linli Xu\textsuperscript{1,2\dag}%
}
\affiliations{%
  \textsuperscript{1}School of Computer Science and Technology, University of Science and Technology of China\\
  \textsuperscript{2}State Key Laboratory of Cognitive Intelligence\\
  \textsuperscript{\dag}Corresponding author: \href{mailto:linlixu@ustc.edu.cn}{linlixu@ustc.edu.cn}%
}

\begin{document}
\maketitle

\begin{abstract}
Chemical reaction diagram parsing converts diagrams in patents and scientific articles into machine-readable structured reactions, enabling large-scale extraction of chemical knowledge.
In complex multi-arrow layouts, entity grounding and role assignment require global spatial reasoning, while long structured decoding is susceptible to omissions and mis-groupings.
We exploit an arrow-centric inductive bias: reactants, products, and conditions are typically arranged around arrows, whose types also encode reaction semantics.
Our \textbf{\method{}} (\textbf{A}rrow \textbf{a}s \textbf{A}nchor \textbf{R}eaction \textbf{P}arsing) first predicts a structured arrow list and then parses reactions conditioned on this explicit intermediate representation.
A cascaded curriculum transfers arrow-conditioned parsing from privileged ground-truth arrow prompts to self-predicted arrows, and sequence-level optimization aligns structured outputs with task metrics.
Using 1,240 manually annotated diagrams together with rule-generated synthetic layouts, \method{} achieves strong in-domain accuracy and public cross-dataset transfer, with its largest benefits on diagrams containing diverse arrow semantics and many reactions.
The code repository is available at \url{https://github.com/ZroneWu/A3RP-Code}.

\end{abstract}

% Add the OpenReview paper ID here once assigned.

\section{Introduction}
\label{sec:introduction}

Chemical reaction diagram parsing aims to convert reaction diagrams in patents and scientific articles into machine-readable structured reactions \cite{qian2023rxnscribe,chen2025rxnim,song2026rxncaption}. Accurate automated parsing could enable large-scale mining of reaction information from the chemical literature and support downstream applications such as reaction retrieval, synthesis planning, and reaction-condition reasoning \cite{yang2025fromwhat}. Formally, given a reaction-diagram image, the task is to recover a \emph{set of reactions}, each represented by three \emph{lists}---reactants, conditions, and products. The elements of these lists are grounded entities in the image, including molecular structures \cite{qian2023molscribe,rajan2021decimer,filippov2009optical,tang2025crop} and condition texts. Unlike conventional grounding tasks that localize objects independently, reaction diagram parsing must jointly perform (i) \emph{entity grounding}, which identifies and localizes relevant entities, and (ii) \emph{role assignment}, which groups entities into reaction instances and assigns each entity a reactant, condition, or product role according to the shared global layout \cite{ai2024extracting,zhong2023reaction}. These two subproblems are tightly coupled, especially in multi-arrow diagrams: the role and reaction membership of an entity depend not only on its local appearance, but also on its spatial relationships with surrounding arrows, structures, and texts. Consequently, a local grounding or decoding error can alter reaction boundaries and propagate through the structured output, resulting in omitted entities, confused roles, incorrect groupings, or hallucinated reactions. This global reasoning problem is further complicated by the information-dense nature of reaction diagrams, their substantial stylistic variation, and their compact encoding of multi-step processes.

\begin{figure}[t]
  \centering
  \includegraphics[width=\columnwidth]{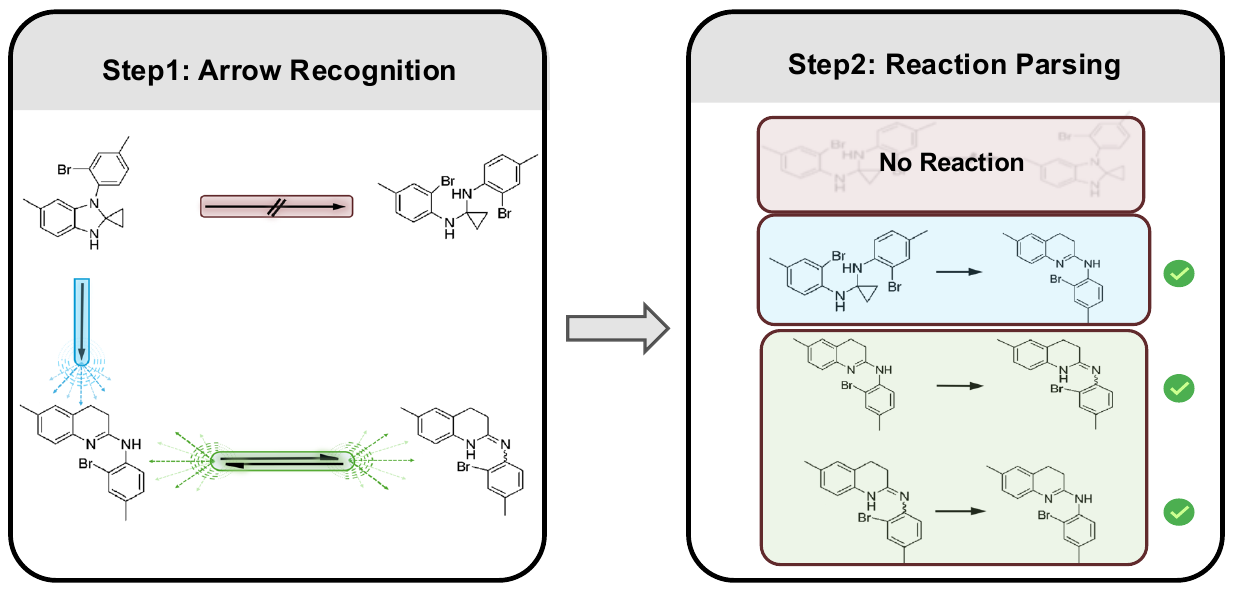}
  \caption{Arrow-anchored two-step decoding. Within one continuous autoregressive sequence, the model first predicts arrows as an explicit intermediate representation, then generates reactions conditioned on the resulting layout scaffold.}
  \label{fig:intro}
\end{figure}

In this setting, arrows connect diagram geometry with reaction semantics, serving as both spatial anchors and semantic carriers.
\emph{Spatially}, an arrow organizes the elements of a reaction: reactants typically lie near its tail, products near its head, and conditions around its body. In cluttered multi-arrow layouts, the resulting arrow ``scaffold'' as shown in \Cref{fig:intro} also provides a global inventory for enumerating and disambiguating reactions.
\emph{Semantically}, arrow types encode information beyond geometry. For example, bidirectional arrows instantiate both forward and reverse reactions, whereas \emph{no-reaction} arrows should instantiate none.
Yet many end-to-end diagram-to-structure parsers do not explicitly model arrow cues, leading to recurring failure modes in complex layouts:
(i) missing reactants/products for multi-input or multi-output arrows,
(ii) confusion between reactants, products, and conditions, and
(iii) incomplete coverage when a diagram contains many reactions.
Without explicit arrow modeling, these failure modes can become more pronounced under cluttered multi-arrow layouts.

Motivated by these observations, we treat arrow recognition as an intermediate representation and use predicted arrows as global anchors for reaction parsing. Relative to direct diagram-to-reaction parsing, we propose \method{} (\textbf{A}rrow \textbf{a}s \textbf{A}nchor \textbf{R}eaction \textbf{P}arsing), which derives complementary benefits from explicit arrow modeling during both training and inference. At training time, supervision of arrow locations and types exposes the spatial and semantic cues that govern entity grouping and role assignment, thereby improving the parsing accuracy of individual reactions. At inference time, we adopt an arrow-anchored two-step decoding scheme within a single continuous autoregressive sequence: the model first predicts all arrows and then generates reactions conditioned on the resulting scaffold. By establishing a global inventory before reaction generation, this scaffold guides reaction discovery and ordering, improving coverage and reducing ambiguity in complex diagrams.

\method{} follows a three-stage training recipe: domain adaptation (DA), supervised fine-tuning (SFT), and reinforcement learning (RL) \cite{ouyang2022training}.
DA adapts a pretrained vision-language backbone to reaction diagrams using large-scale, rule-generated synthetic data with diverse layouts, thereby initializing structural perception before real-data training.
SFT then progressively develops arrow-aware reaction parsing through a cascaded curriculum. First, \emph{Arrow Recognition (AR)} learns arrow localization and type classification. Next, \emph{Arrow-Privileged Parsing (APP)} learns reaction parsing from ground-truth arrows supplied as privileged prompts. Finally, \emph{Arrow-Self-Conditioned Parsing (ASP)} transfers these capabilities to the non-privileged setting used at test time, where the model conditions on its own predicted arrows.
To mitigate exposure bias in long structured generation, we further apply GRPO-style sequence-level RL~\cite{shao2024deepseekmath} with a composite reward.

% \paragraph{Contributions.}
This paper makes the following contributions:
\begin{itemize}
  \item \textbf{Arrow-anchored task reformulation.} We cast reaction diagram parsing as a two-step decoding process within a single continuous autoregressive sequence: it first predicts arrows and then parses reactions conditioned on them, making the arrow scaffold an explicit intermediate representation and a test-time anchor.
  \item \textbf{Arrow-centric DA--SFT--RL training.} We combine rule-generated structural adaptation, an \ar{} $\rightarrow$ \irp{} $\rightarrow$ \arrp{} curriculum, and order-aware sequence optimization to learn and preserve arrow-conditioned parsing.
  \item \textbf{Improved performance and diagnostic evidence.} \method{} achieves strong in-domain and cross-dataset parsing performance, delivers its largest gains on complex multi-arrow diagrams, and exhibits systematic sensitivity to controlled scaffold perturbations \Cref{fig:complexity_analysis}.
\end{itemize}

\section{Related Work}
\label{sec:related-work}

\subsubsection{Pipeline-Based Approaches.}
Reaction extraction from diagrams has traditionally relied on \emph{modular pipelines} comprising pre-processing, arrow and entity detection, OCR, and heuristic grouping with hand-crafted spatial rules.
\emph{Arrow recognition} is central to this design: detected arrows serve as semantic anchors whose locations guide entity grouping and chemical-role assignment \cite{wilary2023reactiondataextractor}.
Representative methods include rule-driven toolkits \cite{wilary2021reactiondataextractor,leung2024smicrm,beard2020chemschematicresolver,park2009automated} and detection-based systems that incorporate learned visual components \cite{wilary2023reactiondataextractor,shah2024chemscraper,rajan2020decimer}; both retain an arrow-centric pipeline.
Although effective in clean settings, they remain limited by local heuristics and weak global reasoning.

\subsubsection{Learning-Based Approaches.}
Learning-based methods for reaction diagram parsing broadly follow two lines.
The first adopts the \emph{pixel-to-sequence} paradigm \cite{kim2022ocr,blecher2023nougat}: \rxnscribe{} \cite{qian2023rxnscribe} uses an encoder--decoder architecture to map diagram images directly to structured serializations.
The second builds on pretrained large models, whose instruction-following ability, visual understanding, and broad chemical knowledge provide a strong initialization \cite{zhang2024chemllm,li2025chemvlm}.
Representative models include \rxnim{} \cite{chen2025rxnim}, which follows an LLaVA-like architecture \cite{liu2023visual} that connects a visual encoder to an LLM through a multimodal projector, and \rxncaption{} \cite{song2026rxncaption}, which formulates parsing as visual-prompt-guided captioning in a unified multimodal model.
Despite the importance of arrows in pipeline systems, end-to-end autoregressive parsers in both lines rarely expose them as an explicit organizing scaffold.

\subsubsection{Inductive Bias and Structured Generation.}
Structural priors are widely used in diagram understanding and document intelligence \cite{xu2020layoutlm,huang2022layoutlmv3}.
Across charts, tables, and flowcharts \cite{liu2023matcha,smock2022pubtables,liu2024hrvda}, explicitly modeling layout elements or graph structure can improve interpretability and robustness.
In structured generation, such priors are introduced through \emph{intermediate representations} or \emph{constrained decoding} to reduce uncertainty and ensure parseability.
Examples include tag-delimited linearizations that expose structural boundaries, grammar-constrained decoding that enforces syntactic validity \cite{willard2023efficient,scholak2021picard}, and schema-guided generation that restricts outputs to predefined structures \cite{wei2022chain,poesia2022synchromesh}.
However, end-to-end reaction-diagram parsers rarely train explicitly for the \emph{structural complexity} of multi-arrow layouts through mechanisms such as arrow-conditioned grounding and role assignment.
They may therefore struggle with rare patterns or cluttered diagrams where arrow semantics provide the main organizing principle.
Our approach turns the arrow-centric prior of modular pipelines into a learnable intermediate representation, cascaded curriculum, and order-aware objective within an end-to-end autoregressive parser.

\begin{figure*}[t]
  \hspace*{0.04\textwidth}%
  \includegraphics[width=0.92\textwidth]{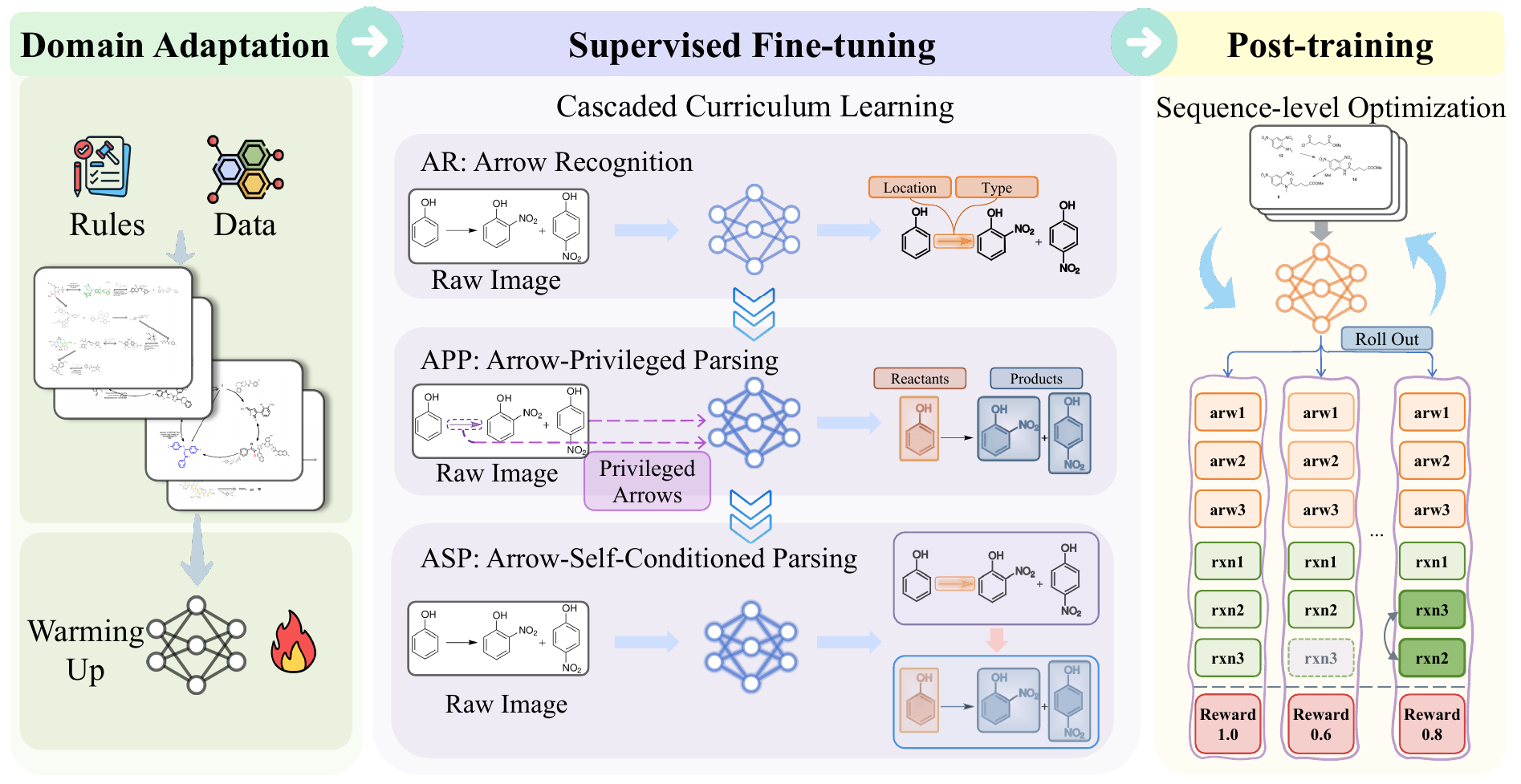}
  \hspace*{0.04\textwidth}%
  \caption{Overview of \method{}. The DA--SFT--RL recipe uses an \ar{} $\rightarrow$ \irp{} $\rightarrow$ \arrp{} curriculum to transfer arrow-conditioned parsing to test-time self-conditioning within a single arrow-then-reaction sequence; APP can additionally use subset-augmented privileged prompts.}
  \label{fig:method}
\end{figure*}

\section{Method}
\label{sec:method}
We present \textbf{\method{}} (\textbf{A}rrow \textbf{a}s \textbf{A}nchor \textbf{R}eaction \textbf{P}arsing), which reformulates reaction parsing as a two-step decoding process within a single continuous autoregressive sequence.
\method{} models arrow cues explicitly, treating arrow recognition as an \emph{intermediate representation} and the predicted arrow list as a test-time \emph{global anchor}.
This design addresses two coupled challenges in complex multi-arrow layouts: entity grounding and role assignment depend on arrow structure, while long structured decoding is susceptible to omissions and drift.
% We first formalize the reaction parsing task and the structured serialization format in \cref{sec:method:task}.
% In \cref{sec:method:anchor}, we present our core decoding strategy, where predicted arrows serve as global anchors to guide reaction generation.
% We then describe the training pipeline that imparts this capability: \cref{sec:method:synth} introduces our synthetic data generator for domain adaptation; \cref{sec:method:training} details the cascaded curriculum for supervised fine-tuning; and \cref{sec:method:rl} explains the sequence-level reinforcement learning used to align the model with task metrics.

\subsection{Task Definition and Output Serialization}
\label{sec:method:task}

\paragraph{Reaction parsing task} 
Given a reaction-diagram image $I$, the goal is to extract a \emph{set of reactions} $R=\{r_1,r_2,\ldots,r_N\}$.
Each reaction $r_i$ contains three lists of grounded entities: reactants, conditions, and products.
We represent this set as an autoregressive structured sequence using a deterministic linearization.
Reactions follow the same canonical spatial order as the arrows: top to bottom, then left to right.

\paragraph{Serialization format}
To model the set-valued reaction output autoregressively, we serialize it using hierarchy-aware tags, which are registered as special tokens in the tokenizer.
\texttt{<rxn>} marks the start of a reaction, while \texttt{<rct>}, \texttt{<cnd>}, and \texttt{<prd>} delimit its reactant, condition, and product segments.
This compact and unambiguous grammar enables deterministic parsing and stabilizes alignment in long outputs.
Compared with punctuation-heavy formats such as JSON, the atomic tags shorten the generated sequence and reduce malformed outputs, especially when many reactions must be emitted.
Appendix~\ref{app:serialization} provides the complete grammar and examples.

\paragraph{Arrow recognition formulation.}
Arrow recognition predicts a list of instances, each encoded as \texttt{<arw> x1 y1 x2 y2 <type>}.
We distinguish six arrow types: \texttt{<sin>} for a single direction, \texttt{<bid>} for two directions, \texttt{<m21>}, \texttt{<12m>}, and \texttt{<m2m>} for branching or merging arrows, and \texttt{<nor>} for no-reaction arrows.
These types determine reaction instantiation under the evaluation protocol: \texttt{<bid>}, for example, represents two opposite-direction reactions, whereas \texttt{<nor>} represents none.
Concrete serialization examples are provided in Appendix~\ref{app:serialization}.

\subsection{Arrow as Anchor: Two-Step Decoding with Order Consistency}
\label{sec:method:anchor}

The arrow-as-anchor design operates at two complementary scales.
At the \emph{reaction level}, arrow supervision provides explicit local neighborhoods for entity grouping and role assignment, together with arrow-type semantics.
At the \emph{sequence level}, the predicted arrow list forms a compact test-time \emph{scaffold} that stabilizes long structured generation in complex layouts.

\paragraph{Arrow scaffold for two-step decoding}
We decode a single structured sequence in two ordered steps:
(i) \emph{list all arrows} in the diagram as \texttt{<arw> ...} records, and
(ii) \emph{list all reactions} as \texttt{<rxn> ...} records.
During reaction generation, the arrow list remains in context as a global layout scaffold.
This ordering is intentionally asymmetric: reaction parsing must ground many molecular structures and condition texts and assign them to reactant, condition, and product roles, whereas arrow recognition emits only a compact list of sparse arrow locations and types.
Arrow recognition is therefore an easier auxiliary task with limited additional reasoning and generation cost relative to the subsequent reaction serialization.
This ``scaffold-then-fill'' strategy maintains an explicit inventory of arrow locations and types, helping the decoder track reaction centers in multi-reaction diagrams.
A reaction-only decoder must instead remember which centers it has covered while producing a long structured output, increasing the risk of omissions, duplicates, and role drift.

% Concretely, the \arrp{} output takes the form:
% \begin{verbatim}
% <arw> x1 y1 x2 y2 <type>  <arw> x1 y1 x2 y2 <type>  ...
% <rxn> <rct> ... <cnd> ... <prd> ...
% <rxn> <rct> ... <cnd> ... <prd> ...
% \end{verbatim}
% with arrows and reactions emitted in a consistent spatial order.

\paragraph{Order consistency}
To effectively exploit the predicted arrow scaffold during reaction parsing, the model must learn the correspondence between arrow anchors and generated reaction blocks. Explicitly modeling this correspondence through direct matching is difficult during the learning procedure, especially in long sequences containing multiple reactions, where the model must associate each reaction block with an arrow appearing earlier in the context. Moreover, a strict one-to-one formulation is inappropriate because some arrows may correspond to multiple reactions, whereas no-reaction arrows correspond to none. We therefore introduce a structural prior that encourages reaction blocks to follow the canonical spatial order of the predicted arrows. This induces a monotonic rank consistency between the arrow and reaction lists, simplifying their association while reducing omissions and role drift. We instantiate this prior in both SFT and RL: supervised targets are constructed to preserve a consistent ordering between the arrow scaffold and the reaction sequence, while RL further reinforces this alignment through an explicit order-consistency reward in \cref{sec:method:rl}.

% \subsubsection{Where the bias is applied}
% We apply the order-consistency bias in three places.
% First, we impose a canonical ordering on supervised targets by sorting ground-truth arrows in a fixed scan order and arranging reaction outputs accordingly.
% Second, we include an explicit instruction that asks the model to output arrows first and then reactions in the same order, following \cref{sec:appendix:prompts}.
% Third, we reward order consistency explicitly with $R_{\text{con}}$ during reinforcement learning, as defined in \cref{sec:method:rl}.

\subsection{Scalable Data Synthesis for Domain Adaptation}
\label{sec:method:synth}

We adapt the model to reaction-diagram structure using 100k rule-generated diagrams that require no additional human annotation.
The synthesis pipeline composes molecular-structure patches, condition text, and arrow primitives into multi-arrow diagrams from four layout families: \emph{single-row}, \emph{multi-row}, \emph{tree-like}, and \emph{graph-like}.
Together with the four layout families, more than ten visual arrow styles and templates diversify the structural supervision while preserving the six semantic types defined above, producing diverse and high-quality synthetic data.
During this stage, model learns layout, grounding, and role-assignment priors, initializing structural perception before upcoming real-world data training.
Appendix~\ref{app:synthetic} provides the complete four-family gallery (Figure~\ref{fig:synthetic_examples_full}) and generator details.

\subsection{Cascaded Training Curriculum}
\label{sec:method:training}

After domain adaptation, we perform supervised fine-tuning (SFT) on human-annotated reaction diagrams. To teach the model to recognize arrows and use them as anchors for reaction parsing, we design a cascaded curriculum that progresses from isolated arrow recognition to privileged and self-conditioned reaction parsing. 

\begin{enumerate}
\item \textbf{Phase 1: Arrow Recognition (\ar{}).}
Given the image, the model is trained to output only the arrow list (both locations and types), independently of the more complex reaction-parsing task.
This phase focuses the model on global layout and arrow semantics before introducing reaction parsing.

\item \textbf{Phase 2: Arrow-Privileged Parsing (\irp{}).}
The model parses reactions from the image and a \emph{ground-truth arrow list} supplied as a text prompt.
The privileged arrows isolate entity grounding and role assignment from arrow recognition noise, providing a clean supervisory signal.
However, clean prompts may still allow the model to bypass the arrow sequence and reconstruct the full reaction list directly from the image.
As an extension to APP, we therefore define \emph{Scaffold Subset Augmentation}: while keeping the image unchanged, we remove a prefix, suffix, central span, or both edge spans from the ordered arrow list using \texttt{drop\_prefix}, \texttt{drop\_suffix}, \texttt{drop\_center}, or \texttt{drop\_edges}, and retain only the reactions mapped to the remaining arrows as the target.
These counterfactual pairs are designed to encourage the reaction output to follow the supplied scaffold more faithfully, while retaining image evidence and imposing no hard mask at inference.

\item \textbf{Phase 3: Arrow-Self-Conditioned Parsing (\arrp{}).}
The model is trained on the full end-to-end task: generating the arrow list first, then generating reactions conditioned on its own predicted arrows.
This phase bridges the gap between training and inference.
It transfers the oracle arrows conditioned reaction parsing capabilities learned in \irp{} to the non-privileged setting, where the model must rely on the ``arrow scaffold'' it constructs itself.
\end{enumerate}

\subsection{Sequence-Level Reinforcement Learning}
\label{sec:method:rl}
\paragraph{Exposure bias in long structured outputs.}
During supervised fine-tuning, the model conditions on ground-truth prefixes, but at inference time, it conditions on its own potentially erroneous predictions.
This mismatch is particularly harmful for long structured sequences, where early mistakes can lead to cascading formatting errors, omissions, and mis-groupings \cite{bengio2015scheduled,ranzato2015sequence}.

\paragraph{RL for structured parsing.}
Group Relative Policy Optimization (GRPO) \cite{shao2024deepseekmath} optimizes sequence-level rewards over sampled outputs. By training on trajectories sampled autoregressively from the current policy, RL exposes the model to its own generated prefixes, bringing the training process closer to the inference-time regime.
We use DAPO (Decoupled Clip and Dynamic Sampling Policy Optimization) \cite{yu2025dapo}, which augments GRPO with token-level averaging, decoupled clipping, and online filtering.
For each input, we sample a group of outputs, evaluate their rewards, and compute within-group relative advantages for the policy update.
The resulting objective favors outputs that are both parseable and accurate under the task metric.

\paragraph{Reward design.}
We define the total reward below:
\begin{equation}
R = \lambda_{\text{fmt}} R_{\text{fmt}} + \lambda_{\text{F1}} R_{\text{F1}} + \lambda_{\text{con}} R_{\text{con}}.
\label{eq:reward}
\end{equation}
The format reward $R_{\text{fmt}}$ equals one when the output parses into a valid arrow list and reaction set, and zero otherwise.
The accuracy reward $R_{\text{F1}}$ is the sample-level soft-match reaction F1 from the official \rxnscribe{} evaluator.
The consistency reward $R_{\text{con}}$ encourages the arrow and reaction sequences to follow the same order: the evaluator matches predicted arrows and reactions to their ground-truth IDs and maps each matched reaction ID to its associated arrow ID.
After restricting both ordered ID sequences to their common items, we compute normalized Kendall agreement \cite{kendall1938new}, so $R_{\text{con}}\in[0,1]$ is largest when reactions follow the arrow order.
Appendix~\ref{app:order} provides the complete matching procedure, normalization, and edge cases.

% \begin{figure}[t]
% \centering
% \resizebox{\linewidth}{!}{%
% \begin{tikzpicture}[
%     node distance=0.4cm and 0.6cm,
%     >=stealth,
%     every node/.style={font=\footnotesize},
%     box/.style={draw, rounded corners=2pt, minimum height=0.65cm, align=center, inner sep=4pt},
%     arr/.style={->, thick},
% ]

% % Step 1: Match predictions to GT
% \node[box, fill=blue!10] (match) {%
%   \textbf{Match to GT}\\[1pt]
%   $\hat{a}_i \!\to\! A_{\text{ids}}$,\;
%   $\hat{r}_j \!\to\! R_{\text{ids}}$};

% % Step 2: Map reactions to arrow IDs
% \node[box, fill=orange!10, right=of match] (map) {%
%   \textbf{Map via $m$}\\[1pt]
%   $B_{\text{ids}} = [m(r) \mid r \!\in\! R_{\text{ids}}]$};

% % Step 3: Kendall distance
% \node[box, fill=green!10, right=of map] (kendall) {%
%   \textbf{Kendall distance}\\[1pt]
%   align $A_{\text{ids}},B_{\text{ids}}$;\;
%   $D_K \!=\!$ inversions};

% % Step 4: Reward
% \node[box, fill=red!10, right=of kendall] (reward) {%
%   $R_{\text{con}} \!=\! 1 - \tfrac{2D_K}{L(L\!-\!1)}$};

% % Arrows
% \draw[arr] (match) -- (map);
% \draw[arr] (map)   -- (kendall);
% \draw[arr] (kendall) -- (reward);

% \end{tikzpicture}%
% }
% \caption{Computation of the order-consistency reward $R_{\text{con}}$.}
% \label{fig:order_consistency}
% \end{figure}

\section{Experiments}
\label{sec:experiments}

\subsection{Experimental Setup}
\label{sec:experiments:setup}

\paragraph{Data.}
Stage~1 domain adaptation (DA) uses 100k rule-generated diagrams: 40k branching, 40k graph-like, and 10k each with single-row and multi-row layouts.
Stage~2 supervised fine-tuning (SFT) uses the 1,240 real diagrams from \rxnscribe{}, annotated with additional arrow locations, arrow types, and arrow--reaction mappings. To study data scaling, we additionally annotate arrow information for 3,500 public images \cite{tang2026robustrdp} after verifying no overlap with either test set.
These annotations define separate datasets for \ar{}, \irp{}, and \arrp{}.
Following \rxnscribe{}, random rotation, flipping, and image concatenation expand the training set by 60$\times$.
Stage~3 builds the RL dataset from \arrp{} examples after filtering samples at the extremes of the reaction-count distribution.
For public cross-dataset evaluation, we use the 400-image RxnCaption test split.

\paragraph{Training and evaluation.}
We train Qwen2.5-VL-7B \cite{bai2025qwen25vltechnicalreport} on eight NVIDIA H100 GPUs using AdamW, cosine learning-rate decay, and a 0.03 warmup ratio.
Images are downsampled to at most $1000\times1000$ pixels.
Each stage runs for no more than one epoch, with stage-specific learning rates and batch sizes.
During DA, \ar{}, and \irp{}, we update the vision encoder, multimodal projector, and language model.
During \arrp{} and RL, we freeze the visual components and update only the language model.
We compare with the pipeline-based ReactionDataExtractor \cite{wilary2021reactiondataextractor,wilary2023reactiondataextractor} and OChemR \cite{kwon2024machine}, as well as the learning-based \rxnscribe{} \cite{qian2023rxnscribe}, \rxnim{} \cite{chen2025rxnim}, and \rxncaption{} \cite{song2026rxncaption}.
To control for model capacity, \method{} uses a 7B-scale multimodal backbone, matching the scale of \rxnim{} and \rxncaption{}.
Following prior work, we report reaction-level precision, recall, and F1 under \emph{Hard Match} and \emph{Soft Match}; Hard Match requires stricter, role-aware entity agreement.
Appendices~\ref{app:serialization}, \ref{app:reaction-evaluation}, and \ref{app:extended} detail the output grammar and prompts, evaluator, and additional empirical controls, respectively.

\subsection{Overall Effectiveness}
\label{sec:experiments:overall}
\label{sec:experiments:main}

\begin{table*}[!t]
  \centering
  \small
  \setlength{\tabcolsep}{2.2pt}
  \renewcommand{\arraystretch}{1.0}
  \begin{tabular*}{\textwidth}{@{\extracolsep{\fill}}l r ccc@{\hskip 5pt}ccc@{\hskip 9pt}ccc@{\hskip 5pt}ccc@{}}
    \toprule
    \multirow{3}{*}{Method} & \multirow{3}{*}{\shortstack{\# Real\\images}}
      & \multicolumn{6}{c}{RxnScribe}
      & \multicolumn{6}{c}{RxnCaption-test} \\
    \cmidrule(lr){3-8} \cmidrule(lr){9-14}
      & & \multicolumn{3}{c}{Hard Match} & \multicolumn{3}{c}{Soft Match}
      & \multicolumn{3}{c}{Hard Match} & \multicolumn{3}{c}{Soft Match} \\
    \cmidrule(lr){3-5} \cmidrule(lr){6-8}
    \cmidrule(lr){9-11} \cmidrule(lr){12-14}
      & & P & R & F1 & P & R & F1 & P & R & F1 & P & R & F1 \\
    \midrule
    \multicolumn{14}{c}{\textit{Pipeline-based approaches}} \\
    \midrule
    R.D.E. & 150
      & 4.1 & 1.3 & 1.9 & 19.4 & 5.9 & 9.0
      & -- & -- & -- & -- & -- & -- \\
    OChemR & 49,846
      & 4.4 & 2.8 & 3.4 & 12.4 & 7.9 & 9.6
      & -- & -- & -- & -- & -- & -- \\
    \midrule
    \multicolumn{14}{c}{\textit{Closed-source LLMs (Zero Shot)}} \\
    \midrule
    Gemini 3.1 Pro Preview & --
      & 33.8 & 24.5 & 28.4 & 70.1 & 51.0 & 59.0
      & -- & -- & -- & -- & -- & -- \\
    GPT-6.1 Sol & --
      & 55.6 & 67.9 & 61.1 & 71.8 & 84.4 & 77.6
      & -- & -- & -- & -- & -- & -- \\
    Gemini 4 Argon & --
      & 57.3 & 57.9 & 57.6 & 77.8 & 78.8 & 78.3
      & -- & -- & -- & -- & -- & -- \\
    \midrule
    \multicolumn{14}{c}{\textit{Learning-based approaches}} \\
    \midrule
    RxnScribe & 1,240
      & 72.3 & 66.2 & 69.1 & 83.8 & 76.5 & 80.0
      & 47.4 & 27.6 & 34.9 & 62.1 & 36.4 & 45.9 \\
    RxnIM & 60,200
      & 74.7 & 69.7 & 72.1 & 86.9 & 82.8 & 84.8
      & 48.8 & 30.3 & 37.4 & 52.9 & 32.8 & 40.5 \\
    RxnCaption & 17,608
      & 71.6 & 72.7 & 72.2 & 85.3 & 87.1 & 86.2
      & 55.3 & 54.9 & 55.1 & 66.5 & 63.9 & 65.2 \\
    \midrule
    \method{} (ours) & 1,240
      & 77.9 & 76.5 & \textbf{77.2}
      & 88.8 & 87.2 & \textbf{88.0}
      & 50.5 & 44.8 & 47.5
      & 65.9 & 58.6 & 62.0 \\
    \method{} (ours)$^\dagger$ & 4,740
      & 83.6 & 84.7 & \textbf{84.1}
      & 91.2 & 92.6 & \textbf{91.9}
      & 54.1 & 56.2 & \textbf{55.1}
      & 71.0 & 73.3 & \textbf{72.1} \\
    \bottomrule
  \end{tabular*}
  \caption{Overall reaction-level results (\%) under the unified \rxnscribe{}-based evaluator. P/R/F1 denote precision/recall/F1; a dash indicates an unavailable or inapplicable value.}
  \label{tab:main}
  \label{tab:cross-dataset}
\end{table*}

\begin{figure}[t]
  \centering
  \includegraphics[width=\columnwidth]{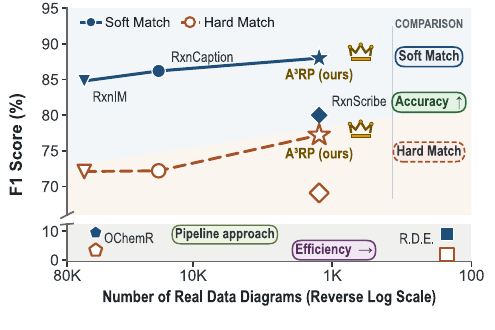}
  \caption{Accuracy versus real-data supervision. \method{} achieves the strongest Hard- and Soft-Match F1 while using only 1,240 real annotated diagrams. The horizontal axis uses a reversed logarithmic scale.}
  \label{fig:data-efficiency}
\end{figure}

\Cref{tab:main} compares in-domain accuracy and public cross-dataset transfer in a unified view.
As highlighted in \Cref{fig:data-efficiency}, \method{} achieves the strongest Hard- and Soft-Match results on \rxnscribe{} while using only its 1,240 real training diagrams.
Relative to the previous state of the art, \method{} improves Hard-Match F1 from 72.2 to 77.2 (\(+5.0\)) and Soft-Match F1 from 86.2 to 88.0 (\(+1.8\)).
It also transfers effectively to RxnCaption-test without using RxnCaption's train set, whereas RxnCaption has in-distribution training data for this test set.
In all, these results show that our arrow-scaffolded training recipe improves reaction parsing, substantially outperforming strong learning-based and VLM baselines that rely on up to \(\sim 50\times\) more human-labeled data. Besides, as shown in \Cref{tab:main}, adding 3,500 public training images improves Hard/Soft F1 by
  6.9/3.9 points on \rxnscribe{} and by 7.6/10.1 points on RxnCaption-test. The gains suggest that \method{} not only performs well with limited training data but also continues to benefit from broader real-image supervision.

\paragraph{Closed-source vision--language baselines.}
We prompt the three closed-source models without task-specific fine-tuning on all 138 \rxnscribe{} test images, using a shared prompt that requests reactants, conditions, and products in JSON with normalized \texttt{xyxy} box coordinates (0--1000). Unparseable responses count as empty predictions. GPT-6.1 Sol attains the highest Hard-Match F1 (61.1) among these baselines, while Gemini 4 Argon attains the highest Soft-Match F1 (78.3). Further study suggests that general-purpose VLMs perform well in describing diagrams verbally but struggle with precise reaction parsing.

\subsection{Ablation Study}
\label{sec:experiments:builds}
\label{sec:experiments:ablation}

\begin{table}[t]
  \centering
  \small
  \setlength{\tabcolsep}{4pt}
  \renewcommand{\arraystretch}{1.0}
  \begin{tabularx}{\columnwidth}{@{}>{\raggedright\arraybackslash}Xrr@{}}
    \toprule
    Variant & Hard F1 & Soft F1 \\
    \midrule
    \multicolumn{3}{l}{\textit{Stage-recipe ablation}} \\
    w/o DA & 70.9 & 82.3 \\
    w/o SFT & 40.0 & 61.1 \\
    w/o RL & 74.6 & 85.2 \\
    Full \method{} & \textbf{77.2} & \textbf{88.0} \\
    \midrule
    \multicolumn{3}{l}{\textit{SFT-curriculum ablation}} \\
    \arrp{} only & 70.9 & 82.7 \\
    w/o \irp{} (\ar{}$\rightarrow$\arrp{}) & 71.2 & 82.9 \\
    \rp{}-Only (no arrow, conventional setting) & 73.5 & 83.3 \\
    \rp{}-Only (no arrow, with supplemental data) & 74.6 & 85.9 \\
    Mixed \ar{}/\irp{}/\arrp{} data & 70.7 & 82.8 \\
    \irp{} (GT-arrow input) & 74.7 & 85.6 \\
    \ar{}$\rightarrow$\irp{}$\rightarrow$\arrp{} & 74.6 & 85.2 \\
    \bottomrule
  \end{tabularx}
  \caption{Complete component and curriculum ablations on \rxnscribe{} (F1, \%). The upper block removes one stage from the full recipe. The lower block compares SFT curricula at the pre-RL checkpoint; \irp{} receives ground-truth arrows, whereas the cascade uses self-generated arrows at inference.}
  \label{tab:ablation}
  \label{tab:expanded-ablations}
\end{table}

\Cref{tab:ablation} separates the contributions of domain adaptation, supervised curriculum design, and sequence-level optimization.
Removing SFT causes the largest collapse, while removing DA reduces the full model by 6.3 Hard-F1 and 5.7 Soft-F1.
RL raises the pre-RL cascade from 74.6/85.2 to 77.2/88.0 Hard/Soft-F1, showing a further 2.6/2.8-point gain by enhancing inference-time arrow recognition and correlated reaction parsing.

Within SFT, adding \ar{} directly before \arrp{} offers only a small gain over \arrp{}-only, whereas the \ar{}$\rightarrow$\irp{}$\rightarrow$\arrp{} cascade reaches 74.6/85.2.
It exceeds the no-arrow \rp{}-Only by 1.1 Hard-F1 and 1.9 Soft-F1 and also outperforms mixing all three datasets.
The  cascade nearly matches privileged \irp{} inference with ground-truth arrows (74.7/85.6), trailing by only 0.1 Hard-F1 and 0.4 Soft-F1 despite using self-generated arrows at test time.
Together, the two blocks show that \irp{} is the key bridge from recognizing arrows to using them for grouping and role assignment, while RL supplies a complementary sequence-level gain.

\subsection{Scaffold Dependence and Attribution}
\label{sec:experiments:scaffold}

\paragraph{Arrow quality and error propagation.}
Arrow recognition reaches 95.2 F1, supporting the use of arrow records as a compact and comparatively reliable intermediate representation.
\begin{table}[t]
  \centering
  \small
  \setlength{\tabcolsep}{5pt}
  \renewcommand{\arraystretch}{1.0}
  \begin{tabularx}{\columnwidth}{@{}>{\raggedright\arraybackslash}Xcr@{}}
    \toprule
    AR-quality bin & \shortstack{Test-set share\\(\%)} & \shortstack{Downstream\\Soft F1} \\
    \midrule
    Perfect arrows & 88.4 & 90.6 \\
    Type or mixed errors & 8.7 & 78.3 \\
    Missed-only errors & 2.9 & 63.2 \\
    \bottomrule
  \end{tabularx}
  \caption{Reaction parsing stratified by arrow-recognition quality on all \rxnscribe{} test images (Soft-Match F1).}
  \label{tab:ar-quality}
\end{table}

\begin{figure}[!t]
  \centering
  \includegraphics[width=\columnwidth]{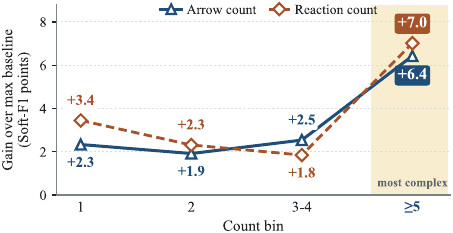}
  \caption{Gain over the stronger baseline across complexity bins, where $\Delta=\mathrm{A}^{3}\mathrm{RP}-\max(\text{RP-Only},\text{\rxnscribe{}})$. Gains peak in the $\geq 5$ bin for both arrow-count ($+6.4$) and reaction-count ($+7.0$) stratifications. The 3--4 bin pools counts before recomputing micro-F1.}
  \label{fig:complexity_analysis}
\end{figure}

\begin{figure*}[!t]
  \centering
  \hspace*{0.15\textwidth}%
  \includegraphics[width=0.70\textwidth]{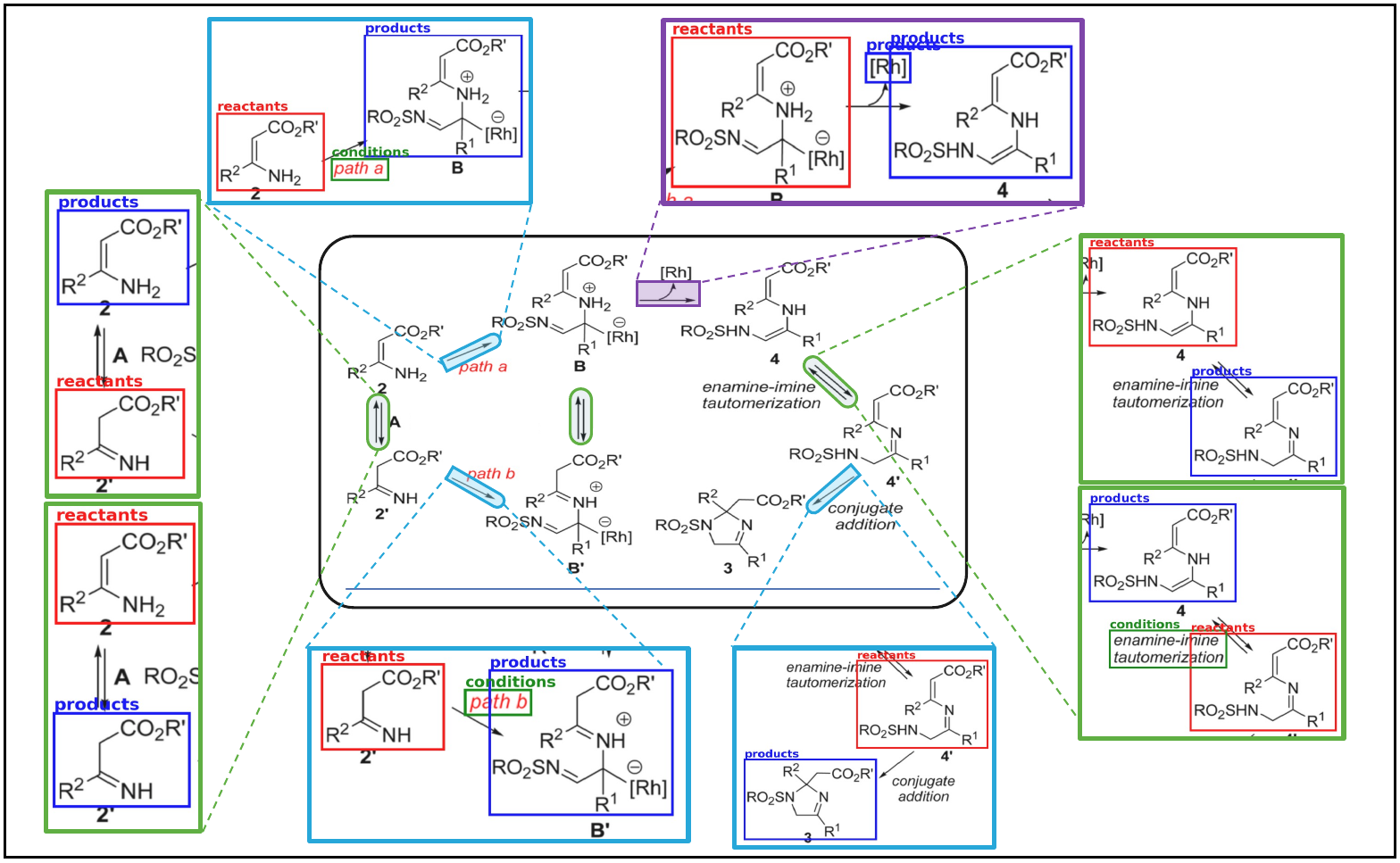}%
  \hspace*{0.15\textwidth}
  \caption{Qualitative case study on a dense multi-step diagram containing unidirectional, bidirectional, branching, and no-reaction arrows. Predicted entities are boxed and color-coded by role: reactants (red), products (blue), and conditions (green); labeled arrows link each arrow type to its corresponding reaction group. The scaffold enables \method{} to disentangle spatially interleaved entities, assign them to the correct roles, and suppress the no-reaction case instead of hallucinating a spurious reaction.}
  \label{fig:case_study}
\end{figure*}

\begin{figure}[!t]
  \centering
  \includegraphics[width=\columnwidth]{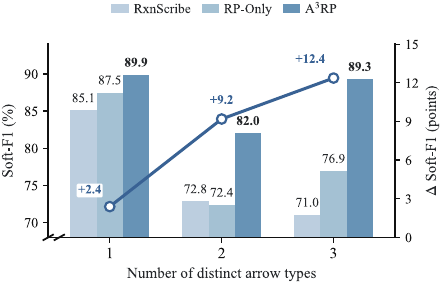}
  \caption{Performance by the number of distinct arrow types in a diagram. Bars show absolute Soft-Match F1 (left axis), while the line shows \method{}'s gain over the stronger of RP-Only and \rxnscribe{} (right axis).}
  \label{fig:arrow-semantics}
\end{figure}

\Cref{tab:ar-quality} exposes substantial heterogeneity hidden by the aggregate arrow-recognition score.
Perfect arrow predictions cover 88.4\% of the test set and correspond to 90.6 downstream reaction Soft-F1.
The score decreases to 78.3 for the 8.7\% with type or mixed errors and to 63.2 for the 2.9\% with missed-only errors.
Thus lower-quality arrow predictions are strongly associated with lower reaction accuracy, with missed arrows forming the most damaging bin.

\begin{table}[t]
  \centering
  \small
  \setlength{\tabcolsep}{2pt}
  \begin{tabular*}{\columnwidth}{@{\extracolsep{\fill}}lr@{\hspace{8pt}}lr@{}}
    \toprule
    Intervention & $\Delta$ Soft-F1 & Intervention & $\Delta$ Soft-F1 \\
    \midrule
    Self-prefill & $0$ & Oracle arrows & $+0.5$ \\
    Position shift & $-9.3$ & Zero-instance & $-16.6$ \\
    Type replacement & $-12.3$ & Partial deletion & $-18.9$ \\
    \bottomrule
  \end{tabular*}
  \caption{Controlled arrow-prefix interventions on \rxnscribe{}-test. $\Delta$ Soft-F1 is measured in points relative to the self-prefill control.}
  \label{tab:scaffold-intervention}
\end{table}

\paragraph{Attributional analysis.}
We fix the image, model, instruction, and decoding procedure, altering only the arrow prefix.
All perturbed scaffolds lower reaction accuracy relative to self-prefill, whereas oracle arrows provide a small gain: partial deletion causes the largest drop, mainly through recall, while position shifts are less damaging than identity or type changes.
Zero-instance performs better than partial deletion, indicating non-monotonic prefix-dependent enumeration without establishing a specific fallback mechanism.
Because these fixed-seed, out-of-distribution interventions retain the original complete annotations as targets, they diagnose dependence on the supplied scaffold rather than natural error frequency or faithful execution of modified scaffolds.

\subsection{Analytical Study}
\label{sec:experiments:where}
\label{sec:experiments:analysis}

\paragraph{Complex layouts.}
Across both stratifications in \Cref{fig:complexity_analysis}, \method{} attains its largest margin over the point-wise maximum of RP-Only and \rxnscribe{} in the $\geq 5$ bin: 6.4 Soft-F1 points by arrow count and 7.0 points by reaction count.
The concentration of the largest margins in these highest-count bins supports our central hypothesis that the arrow scaffold helps enumerate reaction centers and resolve grouping ambiguity when multiple reactions coexist.

\paragraph{Arrow semantics and data efficiency.}
\Cref{fig:arrow-semantics} shows that performance gains grow with arrow-type diversity, reaching 12.4 Soft-F1 points for diagrams containing three distinct arrow types, although this group contains only three images.
This trend is consistent with arrow types governing bidirectional-reaction instantiation and no-reaction suppression.
\Cref{fig:data-efficiency} further shows that \method{} uses only 1,240 real diagrams while outperforming baselines trained on as many as 60,200, suggesting that rule-generated layout supervision complements arrow-anchored prediction.

\section{Conclusion}
\label{sec:conclusion}

We introduced \method{}, which uses arrows as an intermediate representation and test-time anchor for chemical reaction diagram parsing.
Its cascaded \ar{} $\rightarrow$ \irp{} $\rightarrow$ \arrp{} curriculum transfers arrow-conditioned parsing from privileged prompts to self-conditioning, while sequence-level optimization aligns outputs with task metrics.
Gains peak on \rxnscribe{} diagrams with many reactions and arrow types; cross-dataset results support zero-shot transfer.

% BibTeX collects citations from both the main text and the appendix.
{\small\bibliography{references}}

\clearpage
\appendix
\section*{Appendix}
% Appendix aliases and additional-result rows. \providecommand keeps this
% content file reusable from the standalone supplementary-document wrapper.
\providecommand{\method}{A$^3$RP}
\providecommand{\ar}{AR}
\providecommand{\app}{APP}
\providecommand{\asp}{ASP}
\providecommand{\rp}{RP}
\providecommand{\rxnscribe}{RxnScribe}
\providecommand{\ssa}{Scaffold Subset Augmentation}
\providecommand{\mainpaperref}[2]{#2}
\providecommand{\resRLParityAThreeRP}{85.2 & 88.0}
\providecommand{\resRewardNoFormat}{87.5}
\providecommand{\resRewardNoOrder}{86.3}
\providecommand{\resRewardNoFOne}{85.7}
\providecommand{\resRewardFull}{\textbf{88.0}}

This appendix documents the structured output interface, \ssa{}, data and implementation details, the evaluation protocol, and extended analyses for \method{}.
The main text remains self-contained; here, we provide implementation details and additional empirical controls.

\section{Task Interface and Serialization}
\label{app:serialization}

\paragraph{Special tokens.}
We use the reaction token \texttt{<rxn>}; segment tokens \texttt{<rct>}, \texttt{<cnd>}, and \texttt{<prd>}; entity tokens \texttt{<mol>} and \texttt{<txt>}; arrow token \texttt{<arw>}; and arrow-type tokens \texttt{<sin>}, \texttt{<bid>}, \texttt{<m21>}, \texttt{<12m>}, \texttt{<m2m>}, and \texttt{<nor>}.

\begin{table}[b]
  \centering
  \small
  \caption{Input and output for each task variant.}
  \label{app:task-io}
  \begin{tabularx}{\columnwidth}{@{}l>{\raggedright\arraybackslash}X>{\raggedright\arraybackslash}X@{}}
    \toprule
    Task & Input & Output \\
    \midrule
    \ar{} & Diagram image & Arrow list \\
    \rp{} & Diagram image & Reaction list \\
    \app{} & Diagram image and ground-truth arrow list & Reaction list \\
    \asp{} & Diagram image & Arrow list, then reaction list \\
    \bottomrule
  \end{tabularx}
\end{table}

\begin{table}[b]
  \centering
  \small
  \caption{Arrow types and their reaction-instance semantics.}
  \label{app:arrow-types}
  \begin{tabularx}{\columnwidth}{@{}l>{\raggedright\arraybackslash}X>{\raggedright\arraybackslash}X@{}}
    \toprule
    Token & Meaning & Reaction correspondence \\
    \midrule
    \texttt{<sin>} & Single-direction arrow & One forward reaction \\
    \texttt{<bid>} & Bidirectional arrow & Two reactions, forward and reverse \\
    \texttt{<m21>} & Multi-start, single-end arrow & One reaction with multiple reactants \\
    \texttt{<12m>} & Single-start, multi-end arrow & One reaction with multiple products \\
    \texttt{<m2m>} & Multi-start, multi-end arrow & One reaction with multiple reactants and products \\
    \texttt{<nor>} & No-reaction arrow & No reaction; a generated \texttt{<rxn>} is a false positive \\
    \bottomrule
  \end{tabularx}
\end{table}

\paragraph{Reaction parsing.}
For $N$ reactions, the model emits
\begin{align*}
&\texttt{<rxn> <rct>}\;\mathcal{E}^{(1)}_{\rm rct}\;
  \texttt{<cnd>}\;\mathcal{E}^{(1)}_{\rm cnd}\;
  \texttt{<prd>}\;\mathcal{E}^{(1)}_{\rm prd}\;\cdots\\
&\texttt{<rxn> <rct>}\;\mathcal{E}^{(N)}_{\rm rct}\;
  \texttt{<cnd>}\;\mathcal{E}^{(N)}_{\rm cnd}\;
  \texttt{<prd>}\;\mathcal{E}^{(N)}_{\rm prd}.
\end{align*}
Each list $\mathcal{E}$ may be empty; otherwise, it contains a concatenation of grounded entity records of the form
$x_1\;y_1\;x_2\;y_2\;\texttt{<mol>}$ or
$x_1\;y_1\;x_2\;y_2\;\texttt{<txt>}$.
Integer model-space coordinates are mapped back to the original image coordinate system before evaluation.
All three segment delimiters (\texttt{<rct>}, \texttt{<cnd>}, and \texttt{<prd>}) are emitted even when a list is empty, making the parse deterministic.

\paragraph{Arrow recognition and two-step decoding.}
An arrow is serialized as
\begin{equation*}
\texttt{<arw>}\;x_1\;y_1\;x_2\;y_2\;\texttt{<type>},
\end{equation*}
where \texttt{<type>} belongs to the six-type vocabulary above.
A \texttt{<bid>} arrow corresponds to forward and reverse reaction records; a \texttt{<nor>} arrow produces no reaction record and an associated \texttt{<rxn>} is counted as a false positive.
At inference, \asp{} first emits the ordered arrow list and then the reaction list within one continuous autoregressive sequence.

\subsection{Prompt Templates}
\label{app:prompts}

The following task-specific templates are used for supervised fine-tuning; the \asp{} template is also used for sequence-level RL. For \app{}, the placeholder \texttt{\{arrow\_recognition\}} is filled with either the complete ground-truth arrow list or one of its subsets. In subset examples, target construction retains only the reactions anchored by the supplied arrows, as detailed in \cref{app:ssa}.

\paragraph{Prompt 1: Arrow recognition (\ar{}).}
This template takes the diagram image as its sole input and emits only arrow records.
{\footnotesize
\begin{lstlisting}[style=prompt]
Each image contains one or more chemical reaction flowcharts.
(*@\prompttask{Your task is to analyze the diagram and extract}@*)
(*@\prompttask{structured information about all arrows.}@*)
Output all arrows in the image using the following special token format:
<arw> x1 y1 x2 y2 <type>
Output arrows in top-to-bottom and then left-to-right order.
Where:
x1 y1 = top-left corner of arrow bounding box
x2 y2 = bottom-right corner
<type> is one of:
- <sin> : single-direction arrow
- <bid> : bidirectional arrow
- <m21> : multi-start single-end arrow
- <12m> : single-start multi-end arrow
- <m2m> : multi-start multi-end arrow
- <nor> : no-reaction arrow
Output one <arw> entry per arrow.

Example for multiple arrows:
<arw> 10 20 50 61 <sin>
<arw> 70 25 120 46 <m21>
<arw> 280 28 320 68 <bid>
\end{lstlisting}
}

\paragraph{Prompt 2: Reaction parsing (\rp{}).}
This template receives only the diagram image and emits reaction records without an arrow scaffold.
{\footnotesize
\begin{lstlisting}[style=prompt]
Each image contains one or more chemical reaction flowcharts.
(*@\prompttask{Your task is to identify and extract the structured}@*)
(*@\prompttask{information of each reaction, including reactants,}@*)
(*@\prompttask{products, and reaction conditions.}@*)

Output Format:
The chemical reaction flowchart contains multiple reaction equations. Please output
the bounding box coordinates and content of all reactants, conditions, and products
in each equation using the following special token format:
<rxn><rct>x1 y1 x2 y2<mol>x1 y1 x2 y2<txt><cnd>x1 y1 x2 y2<txt><prd>x1 y1 x2 y2<mol>

Format specifications:
- Each reaction starts with <rxn> token.
- Reactants section starts with <rct> token.
- Conditions section starts with <cnd> token.
- Products section starts with <prd> token.
- Each chemical entity is represented by: x1 y1 x2 y2 <type>.
  - x1, y1: top-left corner coordinates (integer model-space coordinates).
  - x2, y2: bottom-right corner coordinates (integer model-space coordinates).
  - <type>: either <mol> for molecular structures or <txt> for text blocks.
- Multiple reactions should be output sequentially using the same format.
- The reactions should be organized in top-to-bottom and then left-to-right order.
- If a section (reactants/conditions/products) has no entities, the section token
  should still be included.

Example for multiple reactions:
<rxn><rct>10 20 50 60 <mol><cnd>70 25 120 45 <txt><prd>140 22 180 62 <mol>
<rxn><rct>200 30 240 70 <mol><cnd><prd>280 28 320 68 <mol>
\end{lstlisting}
}

\paragraph{Prompt 3: Arrow-privileged parsing (\app{}).}
This template receives the image and a ground-truth arrow list as a scaffold, then emits only reaction records.
{\footnotesize
\begin{lstlisting}[style=prompt]
Each image contains one or more chemical reaction flowcharts.
(*@\prompttask{Your task is to use the given arrows together with the}@*)
(*@\prompttask{diagram to determine the full set of chemical}@*)
(*@\prompttask{reaction equations.}@*)

For each reaction, extract all reactants, reaction conditions, and products based
on how the given arrows connect the molecular structures and text elements, using
the following special token format:
<rxn><rct>x1 y1 x2 y2<mol>x1 y1 x2 y2<txt><cnd>x1 y1 x2 y2<txt><prd>x1 y1 x2 y2<mol>

Format specifications:
- Each reaction starts with <rxn> token.
- Reactants section starts with <rct> token.
- Conditions section starts with <cnd> token.
- Products section starts with <prd> token.
- Each chemical entity is represented by: x1 y1 x2 y2 <type>.
  - x1, y1: top-left corner coordinates (integer model-space coordinates).
  - x2, y2: bottom-right corner coordinates (integer model-space coordinates).
  - <type>: either <mol> for molecular structures or <txt> for text blocks.
- Multiple reactions should be output sequentially using the same format.
- The reactions should be organized in top-to-bottom and then left-to-right order.
- If a section (reactants/conditions/products) has no entities, the section token
  should still be included.

Example for multiple reactions:
<rxn><rct>10 20 50 60 <mol><cnd>70 25 120 45 <txt><prd>140 22 180 62 <mol>
<rxn><rct>200 30 240 70 <mol><cnd><prd>280 28 320 68 <mol>

Hints:
The reaction arrows that appear in the flowchart are provided below. Use them to
determine the full set of chemical reaction equations.
{arrow_recognition}
\end{lstlisting}
}

\paragraph{Prompt 4: Arrow-self-conditioned parsing (\asp{}).}
This template receives only the image and emits the arrow prefix followed by the reaction suffix in one sequence.
{\footnotesize
\begin{lstlisting}[style=prompt]
Each image contains one or more chemical reaction flowcharts.
(*@\prompttask{Your task is to analyze the diagram and extract}@*)
(*@\prompttask{structured information about all arrows and reaction}@*)
(*@\prompttask{equations, including reactants, products, and conditions.}@*)

First, output all arrows in the image using the following special token format:
<arw> x1 y1 x2 y2 <type>
Where:
x1 y1 = top-left corner of arrow bounding box
x2 y2 = bottom-right corner
<type> is one of:
- <sin> : single-direction arrow
- <bid> : bidirectional arrow
- <m21> : multi-start single-end arrow
- <12m> : single-start multi-end arrow
- <m2m> : multi-start multi-end arrow
- <nor> : no-reaction arrow
Output one <arw> entry per arrow.
Output arrows in top-to-bottom and then left-to-right order.

After listing all arrows, output all reaction equations in the order the
corresponding arrows appear. Use the following special token format:
<rxn><rct>x1 y1 x2 y2<mol>x1 y1 x2 y2<txt><cnd>x1 y1 x2 y2<txt><prd>x1 y1 x2 y2<mol>

Specifications:
- Each reaction starts with <rxn>.
- Reactants section starts with <rct>.
- Conditions section starts with <cnd>.
- Products section starts with <prd>.
- Each chemical entity is represented by x1 y1 x2 y2 <type>.
  - x1, y1: top-left corner coordinates (integer model-space coordinates).
  - x2, y2: bottom-right corner coordinates (integer model-space coordinates).
  - <type>: either <mol> for molecular structures or <txt> for text blocks.
- If a section has no entities, the section token should still appear.
- Multiple reactions should be output sequentially using the same format.

Example for multiple arrows:
<arw> 70 23 120 44 <sin>
<arw> 240 29 280 69 <bid>
<rxn><rct>10 20 50 60 <mol><cnd>70 25 120 45 <txt><prd>140 22 180 62 <mol>
<rxn><rct>200 30 240 70 <mol><cnd><prd>280 28 320 68 <mol>
<rxn><rct>280 28 320 68 <mol><cnd><prd>200 30 240 70 <mol>
\end{lstlisting}
}

\paragraph{Teacher forcing and self-conditioning.}
During \asp{} SFT, the arrow and reaction records are concatenated into a single target sequence and optimized with standard teacher forcing.
Consequently, reaction tokens condition on ground-truth arrow tokens in their preceding context during SFT.
At inference, the model generates the arrow prefix itself; RL likewise scores free-running rollouts, so both settings expose reaction generation to model-predicted arrows.

\section{Scaffold Subset Augmentation}
\label{app:ssa}

Let the ordered ground-truth arrow list be $A=(a_1,\ldots,a_M)$ and let $\mathcal{R}(a_i)$ denote the reaction record or records anchored by $a_i$.
\ssa{} extends the privileged \app{} phase while leaving the input image unchanged.
In addition to a clean prompt containing all of $A$, preprocessing constructs four subset prompts:
\texttt{drop\_prefix} removes a contiguous prefix,
\texttt{drop\_suffix} removes a contiguous suffix,
\texttt{drop\_center} removes a central span, and
\texttt{drop\_edges} removes spans from both ends and retains a central span.
For a retained arrow subsequence $A'$, the target is the stable, arrow-ordered concatenation of
$\{\mathcal{R}(a):a\in A'\}$.
Forward and reverse records associated with a \texttt{<bid>} arrow are retained or removed together, whereas \texttt{<nor>} maps to an empty reaction set.

The aggregate clean-to-subset sampling ratio is $3{:}1$: clean prompts are sampled with probability $0.75$, while the four subset operators collectively receive probability $0.25$.
Within the subset category, \texttt{drop\_prefix}, \texttt{drop\_suffix}, \texttt{drop\_center}, and \texttt{drop\_edges} are sampled in a $4{:}4{:}1{:}1$ ratio.
The augmentation is designed to encourage the decoder to follow the supplied arrow scaffold instead of recovering the complete reaction list directly from the image.
It is a soft conditioning contract rather than an inference-time mask: the image remains visible and no architectural constraint prevents recovery from visual evidence.

\section{Data and Implementation}
\label{app:data-implementation}

\subsection{Synthetic Domain-Adaptation Data}
\label{app:synthetic}

The rule-based generator builds diagrams from molecular depictions rendered with Indigo, short condition texts, and parameterized arrow primitives.
It samples arrow type, orientation, stroke style, thickness, head size, and small geometric jitter.
More than ten rendering templates provide visual style diversity.
Entities follow type-dependent spatial constraints: reactants are sampled near arrow tails, products near arrow heads, and conditions near arrow bodies.

We generate four layout families: single-row, multi-row, tree-like, and graph-like layouts.
Within each family, the generator randomizes the number of steps, spacing, auxiliary symbols such as \texttt{+} and \texttt{or}, and background perturbations.
The 100k-image DA set contains 40k branching, 40k graph-like, 10k single-row, and 10k multi-row diagrams.
The synthetic transformations are structural rather than chemically validated and are used only for domain adaptation before SFT on real diagrams.
Because each diagram is composed programmatically, entity grounding and reaction roles are available from the generation process without additional manual labeling.

\begin{figure*}[t]
  \centering
  \includegraphics[width=0.98\textwidth]{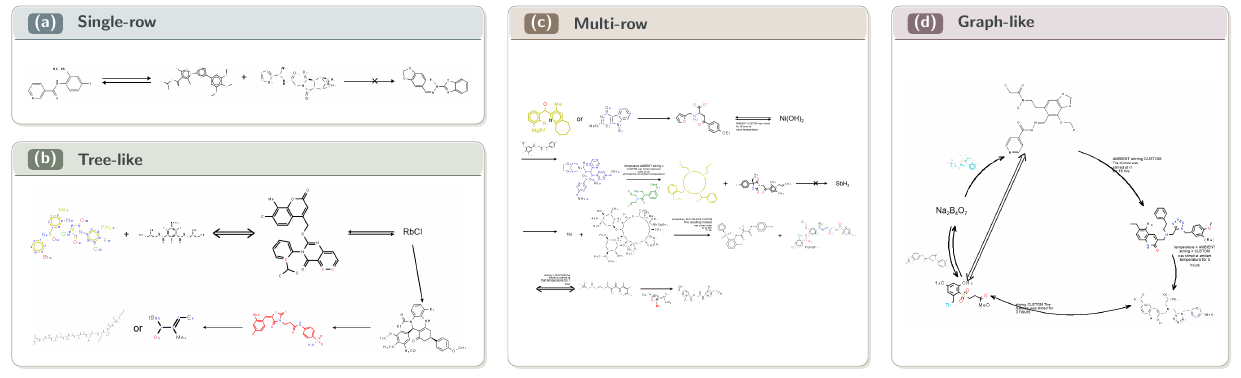}
  \caption{Complete gallery of the four synthetic layout families used for domain adaptation: (a) single-row, (b) tree-like, (c) multi-row, and (d) graph-like. A rule-based engine combines molecular patches, condition text, and arrow primitives; generated transformations need not be chemically valid.}
  \label{fig:synthetic_examples_full}
\end{figure*}

\subsection{Implementation Details}
\label{app:implementation}

\paragraph{Backbone and image processing.}
All stages use Qwen2.5-VL-7B \cite{bai2025qwen25vltechnicalreport}.
Input images are resized while preserving aspect ratio so that neither dimension exceeds 1,000 pixels.
The same structured token vocabulary is used throughout DA, SFT, RL, and inference, keeping the decoder interface unchanged across stages.

\paragraph{Optimization and parameter updates.}
Training uses AdamW with cosine learning-rate decay and a warmup ratio of 0.03 on eight NVIDIA H100 GPUs with 80 GB of memory per GPU.
Each stage runs for at most one epoch.
During DA, \ar{}, and \app{}, the vision encoder, multimodal projector, and language model are updated jointly.
During \asp{} and RL, the visual components are frozen and only the language model is updated.
This schedule first adapts visual grounding to chemical diagrams and then isolates sequence-level learning from changes in visual features.

\begin{table}[t]
  \centering
  \small
  \caption{Stage-wise supervised training hyperparameters.}
  \label{app:hparams-sft}
  \begin{tabular}{lcc}
    \toprule
    Stage & Batch size & Learning rate \\
    \midrule
    DA & 64 & $1\mathrm{e}{-5}$ \\
    \ar{} & 64 & $1\mathrm{e}{-5}$ \\
    \app{} & 32 & $2\mathrm{e}{-5}$ \\
    \asp{} & 32 & $1\mathrm{e}{-5}$ \\
    \bottomrule
  \end{tabular}
\end{table}

\begin{table}[t]
  \centering
  \small
  \caption{Sequence-level RL hyperparameters.}
  \label{app:hparams-rl}
  \begin{tabular}{ll}
    \toprule
    Hyperparameter & Value \\
    \midrule
    \texttt{rollout\_batch\_size} & 128 \\
    \texttt{global\_batch\_size} & 32 \\
    \texttt{clip\_ratio\_low} & 0.15 \\
    \texttt{clip\_ratio\_high} & 0.20 \\
    Learning rate & $1.5\mathrm{e}{-5}$ \\
    Group size & 10 \\
    Temperature & 0.8 \\
    Top-$p$ & 0.97 \\
    $\lambda_{\rm fmt}$ / $\lambda_{\rm F1}$ / $\lambda_{\rm con}$ & 0.1 / 0.7 / 0.2 \\
    \bottomrule
  \end{tabular}
\end{table}

\paragraph{Real-data supervision and augmentation.}
In the base setting, SFT uses the 1,240 real diagrams from \rxnscribe{}, augmented with arrow locations, six-way arrow types, and arrow--reaction associations.
The same diagrams yield separate targets for \ar{}, \app{}, and \asp{} rather than three independently sampled datasets.
For the data-scaling study, we additionally annotate 3,500 public diagrams from RxnLabelData~\cite{tang2026robustrdp} after verifying that they do not overlap either test set, yielding 4,740 real training diagrams in total.
We apply the same \ar{}, \app{}, and \asp{} target construction to these additional diagrams.
Following the base benchmark, random rotation, flipping, and image concatenation expand the real training set by a factor of 60.
The RL pool is built from \asp{} examples and excludes samples at the extreme ends of the reaction-count distribution.

\paragraph{Sequence-level optimization.}
We use DAPO \cite{yu2025dapo}, a GRPO-style optimizer with token-level averaging, decoupled clipping, and dynamic sampling.
The format term equals one only when both the arrow prefix and reaction suffix parse under the fixed grammar.
The accuracy term is the sample-level reaction Soft-Match F1 returned by the \rxnscribe{} evaluator, and the consistency term is defined in \cref{app:order}.
All three terms are computed on fully generated outputs, so the model is directly exposed to its own prefixes during this stage.

\section{Evaluation and Kendall Reward}
\label{app:evaluation}

\subsection{Reaction Evaluation}
\label{app:reaction-evaluation}

We use the public \rxnscribe{} evaluation protocol~\cite{qian2023rxnscribe} for \method{} and all available baseline predictions on the \rxnscribe{} and RxnCaption test sets.
RxnCaption~\cite{song2026rxncaption} instead uses an evaluation protocol that pools reactants, conditions, and products into a single set for matching rather than preserving their roles.
Because this criterion is more permissive, we re-evaluate all available predictions under the role-aware \rxnscribe{} protocol to ensure a unified comparison.

Under the \rxnscribe{} evaluation protocol, generated strings are deterministically parsed at the reaction and segment delimiters.
For each entity, matching uses the evaluator's $0.5$ bounding-box IoU threshold and entity type; matching is performed within a candidate reaction pair.

\paragraph{Hard Match.}
A reaction matches only when its complete reactant, condition, and product sets agree after entity matching, including chemical roles.
This protocol therefore penalizes missing or extra entities, condition-text errors, and reactant/condition/product role errors.

\paragraph{Soft Match.}
Soft Match evaluates molecular entities and pools molecular reactants with molecular reagents or conditions, while retaining the distinction between inputs and products.
It therefore measures whether the molecular transformation was recovered without requiring reactant-versus-reagent discrimination or condition-text agreement.

\paragraph{Aggregation.}
A predicted reaction that matches one ground-truth reaction is a true positive; unmatched predictions and annotations are false positives and false negatives.
Precision, recall, and F1 are micro-averaged over the test set.
The distinction between Hard and Soft Match lies in \emph{semantic-role matching}, not in geometric tolerance: both use the evaluator's $0.5$ IoU criterion.

\subsection{Kendall Order-Consistency Reward}
\label{app:order}

The dataset associates every ground-truth reaction with its anchoring ground-truth arrow through a mapping $m$.
The evaluator first matches predicted arrows to ground-truth arrow IDs and independently matches predicted reactions to ground-truth reaction IDs.
Let $A_{\rm ids}$ be the matched ground-truth arrow IDs in predicted-arrow order.
Let $R_{\rm ids}$ be the matched ground-truth reaction IDs in predicted-reaction order, and map them into arrow-ID space as
\begin{equation}
B_{\rm ids}=[m(r):r\in R_{\rm ids}].
\end{equation}
Unmatched predictions are removed before order scoring.

An arrow may anchor multiple reaction records, as for \texttt{<bid>}, so repeated arrow IDs are disambiguated by attaching a stable occurrence index.
The two indexed sequences are then restricted to their common token set while preserving their respective predicted orders.
This also removes matched arrows with no reaction record, including \texttt{<nor>}, without imposing a one-to-one arrow--reaction assumption.
Let $L$ be the resulting aligned sequence length and $D_K$ the number of discordant pairs between the two orders.
The normalized consistency reward is
\begin{equation}
R_{\rm con}=\begin{cases}
1, & L<2,\\
1-\dfrac{2D_K}{L(L-1)}, & L\geq2.
\end{cases}
\end{equation}
Thus identical orders receive one, while inversions reduce the score according to their pairwise disagreement.
The $L<2$ convention avoids an undefined denominator; the accuracy and format rewards prevent empty or malformed outputs from being rewarded solely through this convention.
The complete RL reward is
\begin{equation}
R=0.1R_{\rm fmt}+0.7R_{\rm F1}+0.2R_{\rm con}.
\end{equation}

\section{Extended Empirical Results}
\label{app:extended}

\subsection{Arrow Recognition and Scaffold Dependence}

The dedicated \ar{} stage attains an arrow-recognition F1 of 95.2 on the \rxnscribe{} test set, supporting the view that arrow recognition is comparatively easy and presents limited risk of downstream error propagation.
Table~\mainpaperref{tab:ar-quality}{3} of the main paper reports the complete arrow-quality stratification.
That binning is observational: it establishes an association between arrow quality and downstream accuracy, but does not isolate a causal effect.
The controlled prefill intervention experiment provides attributional evidence that downstream reaction parsing is sensitive to the supplied arrow scaffold; the results are reported in Table~\mainpaperref{tab:scaffold-intervention}{4} of the main paper.

\subsection{RL Effects and Reward Components}

\begin{table}[t]
  \centering
  \small
  \begin{tabular}{lrr}
    \toprule
    Method & Before RL & After RL \\
    \midrule
    \rp{}-Only (no arrow) & 83.3 & 84.4 \\
    RxnIM & 84.8 & 85.0 \\
    RxnCaption & 86.2 & 86.9 \\
    \method{} & \resRLParityAThreeRP \\
    \bottomrule
  \end{tabular}
  \caption{Soft-Match F1 before and after sequence-level RL.}
  \label{app:rl-parity}
\end{table}

\begin{table}[t]
  \centering
  \small
  \begin{tabular}{lc}
    \toprule
    RL variant & Soft-Match F1 \\
    \midrule
    w/o format reward & \resRewardNoFormat \\
    w/o order reward & \resRewardNoOrder \\
    w/o F1 reward & \resRewardNoFOne \\
    Full reward & \resRewardFull \\
    \bottomrule
  \end{tabular}
  \caption{Ablation of the composite RL reward on \rxnscribe{} (percent).}
  \label{app:reward-ablation}
\end{table}

The order term supplies a sequence-level signal, while the format and task-accuracy terms respectively enforce parseability and reaction correctness.

\section{Qualitative and Failure Analysis}
\label{app:qualitative-failures}

\paragraph{Successful dense layouts.}
The main text provides a verified dense multi-step example containing unidirectional, bidirectional, branching, and no-reaction arrows.
It is not duplicated here; the example illustrates how the predicted scaffold separates spatially interleaved entities before role assignment.

\paragraph{Missed arrows and prefix sensitivity.}
The missed-only bin in Table~\mainpaperref{tab:ar-quality}{3} of the main paper has the lowest downstream Soft-Match F1.
The controlled intervention in Table~\mainpaperref{tab:scaffold-intervention}{4} of the main paper further examines sensitivity to perturbed arrow prefixes while retaining the complete ground-truth reaction target.
This experiment analyzes the prefix sensitivity that motivates \ssa{}; it is not a direct estimate of the augmentation's training benefit.

\paragraph{Type and localization errors.}
Type replacement causes a larger Soft-F1 reduction than coarse position shifts in Table~\mainpaperref{tab:scaffold-intervention}{4} of the main paper.
This is consistent with a type error changing reaction direction or multiplicity, while moderate coordinate noise can still provide a useful coarse anchor.
These are aggregate failure modes rather than claims about unverified individual images.

\end{document}